\documentclass[11pt, a4paper, logo, singlecolumn, copyright]{gensyn}

\usepackage{multirow}
\usepackage{placeins}
\usepackage{mathtools}
\usepackage{tikz}
\usetikzlibrary{arrows.meta,positioning,calc}
\usepackage{xspace}

\newcommand{\tauHArena}{0.07}

\newcommand{\tauHMarket}{0.42}

\newcommand{\tauHTraffic}{0.30}

\newcommand{\nRuns}{1107}
\newcommand{\nMain}{567}
\newcommand{\nFallback}{47}
\newcommand{\gpuHours}{37}
\newcommand{\gpuHoursPrep}{2.4}
\newcommand{\wallHoursGrid}{9.2}
\newcommand{\nDevices}{4}
\newcommand{\runHours}{323}
\newcommand{\gpuHoursSeeds}{22}
\newcommand{\wallHoursSeeds}{4.2}
\newcommand{\nDevicesSeeds}{8}

\newcommand{\tauNewArena}{0.04}

\newcommand{\tauAllArena}{0.05}
\newcommand{\tauAllClusArena}{[0.01, 0.10]}
\newcommand{\tauAllRangeArena}{0.00--0.18}
\newcommand{\tauAllMeanArena}{0.06}

\newcommand{\tauTotAllArena}{0.06}
\newcommand{\tauTotAllClusArena}{[0.01, 0.11]}
\newcommand{\tauTotAllRangeArena}{0.01--0.20}

\newcommand{\tauNewMarket}{0.39}

\newcommand{\tauAllMarket}{0.40}
\newcommand{\tauAllClusMarket}{[0.37, 0.46]}
\newcommand{\tauAllRangeMarket}{0.34--0.51}
\newcommand{\tauAllMeanMarket}{0.44}

\newcommand{\tauTotAllMarket}{0.42}
\newcommand{\tauTotAllClusMarket}{[0.37, 0.46]}
\newcommand{\tauTotAllRangeMarket}{0.35--0.52}

\newcommand{\tauNewTraffic}{0.29}

\newcommand{\tauAllTraffic}{0.29}
\newcommand{\tauAllClusTraffic}{[0.27, 0.32]}
\newcommand{\tauAllRangeTraffic}{0.27--0.37}
\newcommand{\tauAllMeanTraffic}{0.32}

\newcommand{\tauTotAllTraffic}{0.32}
\newcommand{\tauTotAllClusTraffic}{[0.30, 0.34]}
\newcommand{\tauTotAllRangeTraffic}{0.29--0.37}

\newcommand{\abGapArena}{0.128}
\newcommand{\abGapciArena}{[0.121, 0.134]}
\newcommand{\abGapMarket}{0.076}
\newcommand{\abGapciMarket}{[0.066, 0.087]}
\newcommand{\abGapTraffic}{0.093}
\newcommand{\abGapciTraffic}{[0.089, 0.098]}
\newcommand{\nSeedsAll}{6}
\newcommand{\nExtraRuns}{567}

\newcommand{\Fb}{\mathrm{F}}
\newcommand{\Nb}{\mathrm{N}}
\newcommand{\Zb}{\mathrm{Z}}

\title{Realistic but Not Reactive? Decomposing How Learned World Models Predict the Effects of an Agent's Actions on
Other Actors}
\author{John Donaghy}
\affil{Gensyn}
\correspondingauthor={John Donaghy \texttt{<johnny@gensyn.ai>}\\
  Code, simulators and runs: \url{https://github.com/gensyn-ai/realistic-not-reactive}}

\begin{document}

\begin{abstract}
We evaluate how accurately learned world models predict the effects of an agent's actions on other actors.
Three simulator runs share an initial state and noise sequence. Comparing a planned action with a null action
gives its total effect. Repeating the plan with other actors' decisions fixed at their null values gives the
direct effect relative to the null run. The remaining effect is the reaction.
Across \nRuns{} models from seven families, the association between realism rank and reaction NMSE
(squared total-effect error divided by reaction energy) varies by domain (Kendall rank correlations of \tauHArena{} in an arena, \tauHMarket{} in a limit-order
market and \tauHTraffic{} in multi-lane traffic). Using total-effect NMSE and repeating the experiment
on three additional seeds give similar results. Most families capture more of the direct effect than of the
reaction. RSSM and EBM capture little of either in arena and traffic. Exploratory analyses in those domains show
that some more realistic models capture more of the reaction but accumulate larger residual errors over the rollout.
Code, simulators and all runs are available at \url{https://github.com/gensyn-ai/realistic-not-reactive}.

\end{abstract}

\maketitle

% =====================================================================================================================
\section{Introduction}

In multi-actor settings, an action affects the environment both directly and through other actors' decisions.
A market order consumes liquidity before market makers adjust their quotes. A lane change shortens the gap ahead
of the following driver, who may then brake. A planner that misses these responses can misjudge price impact or
the space available for a manoeuvre.

One-step prediction error, trajectory error and rollout distributions measure different aspects of realism.
None directly measures how outcomes change under an alternative action. Learned traffic simulators can retain
their realism scores even when other vehicles respond implausibly to an externally controlled ego vehicle
\citep{p10291,p9248}. Generative order-book models can reproduce market statistics yet misestimate price impact
\citep{p4845}. These studies rely on proxies or empirical laws because logs reveal only the outcome of the action taken.

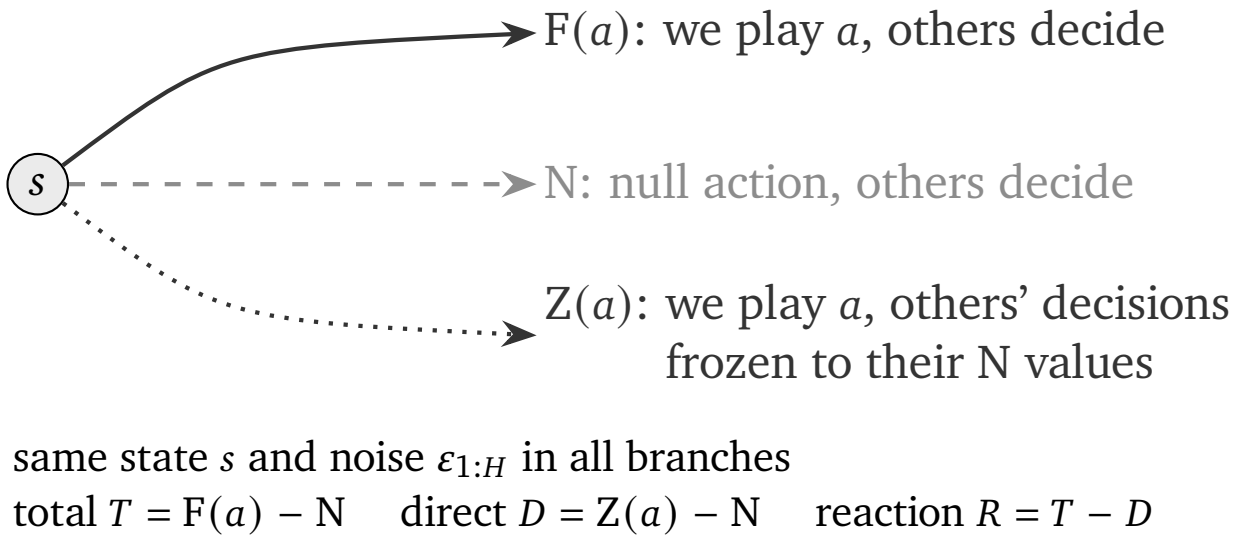
\begin{figure}[t]
\centering
\begin{tikzpicture}[x=1cm,y=1cm,>=Stealth,font=\footnotesize]
  \tikzset{st/.style={circle,draw,fill=black!8,minimum size=4mm,inner sep=0},
           lab/.style={anchor=west,inner sep=1pt}}
  \node[st] (s) at (0,0) {$s$};
  \draw[->,thick,black!80] (s) .. controls (1.2,0.9) .. (3.3,1.0) node[lab] {$\Fb(a)$: we play $a$, others decide};
  \draw[->,thick,black!45,dashed] (s) .. controls (1.2,0) .. (3.3,0) node[lab] {$\Nb$: null action, others decide};
  \draw[->,thick,black!80,dotted] (s) .. controls (1.2,-0.9) .. (3.3,-1.0) node[lab,align=left]
    {$\Zb(a)$: we play $a$, others' decisions\\ \phantom{$\Zb(a)$: }frozen to their $\Nb$ values};
  \node[font=\scriptsize,align=left,anchor=north west] at (-0.3,-1.55)
    {same state $s$ and noise $\varepsilon_{1:H}$ in all branches\\[1pt]
     total $T=\Fb(a)-\Nb$ \quad direct $D=\Zb(a)-\Nb$ \quad reaction $R=T-D$};
\end{tikzpicture}
\caption{All branches replay the same noise. Fixing other actors' decisions at their null values isolates the
direct effect of plan $a$. The difference between the factual and frozen branches measures the reaction.}
\label{fig:branches}
\end{figure}

We measure counterfactual outcomes in simulators with replayable randomness (\cref{fig:branches}). The factual
and null branches compare an ego plan with a null plan. A third branch repeats the ego plan with other actors'
decisions fixed at their null-branch values. Relative to the null branch, this frozen branch measures the direct
effect. Comparing the factual and frozen branches measures the reaction.

The mediators are the full outputs of the other actors' decision rules. Fixing them at their null values defines
a unit-level natural direct effect \citep{pearl2001direct}. A different choice of mediator can change the split.
Prior work uses related decompositions to explain decisions within a known multi-agent causal model
\citep{triantafyllou2024agent,triantafyllou2025counterfactual}.

\paragraph{Contributions.}
We use this decomposition to score learned world models against simulator ground truth (\cref{sec:protocol}).
We provide three vectorised simulators with adjustable reactivity, perception delay and ego action strength
(\cref{sec:testbed}) and release them with all model runs. Across \nRuns{} models from seven families, we compare realism with effect error
and measure direct and reaction capture. An exploratory
analysis examines how errors develop over the rollout.

% =====================================================================================================================
\section{Related work}
\label{sec:related}

\paragraph{World model evaluation.}
World model architectures include recurrent state-space models \citep{hafner2019learning,hafner2025mastering},
diffusion models \citep{p10181}, generative interactive environments \citep{p11097} and joint-embedding predictive
architectures (JEPAs) \citep{assran2023self,bardes2024revisiting,p2982}, including LeJEPA and LeWorldModel
\citep{p3031,p2981}. Common evaluation criteria include prediction loss, reconstruction quality, video metrics
and policy return. FVD and LPIPS can misrank video predictors for control \citep{p10159}, and latent prediction
loss correlates weakly with planning success \citep{p9102}. Models with high task returns can drift under
off-policy actions \citep{p8996}. A JEPA predictor can ignore actions and extrapolate from history
\citep{p9015}. A survey identifies sensitivity to interventions as the least tested property of world models
\citep{p9359}. These diagnostics assess sensitivity to the ego's action without isolating other actors' responses.

\paragraph{Reactive traffic and market simulation.}
Traffic benchmarks such as the Waymo Open Sim Agents Challenge compare simulated and logged trajectory
distributions \citep{montali2023waymo}. In nuPlan-R, replacing rule-based agents with learned
reactive agents changes planner rankings \citep{p10984}. ReactSim-Bench assigns the ego vehicle an off-log plan
and scores other agents' responses using collisions, time to collision and feasibility. Under this intervention,
next-token simulators produce about ten times as many at-fault collisions as when they also control the ego, and
simulator rankings change \citep{p10291}. Higher realism scores do not reliably identify simulators that respond
plausibly to an externally controlled ego \citep{p9248} or detect leakage of private intent between agents
\citep{p4834}. Logs provide no observed reaction to an off-log plan.

Market simulation includes agent-based models such as ABIDES \citep{p11459} and learned order-flow generators
\citep{p11294,p10616,p11231}. Distributional benchmarks \citep{p11378} can reward generators that reproduce
market statistics yet remain exploitable \citep{p11256}. LOB-Impact executes injected orders in the matching
engine and varies whether the generator observes them. This separates learned responses from book mechanics.
Against empirical impact laws, the models produce excessive, persistent impact. Distributional scores predict
impact error inconsistently across stocks \citep{p4845}. On synthetic books, closed-loop performance deteriorates
sharply for a family with reactive agents without a comparable decline for non-reactive families \citep{p11272}.
INTAGS calibrates a simulator to the distribution of an action's effect \citep{p11452}.

\paragraph{Counterfactual evaluation.}
Observational predictors can learn correlates of an action in place of its effect \citep{dehaan2019causal}.
In theory, robustness across interventions requires an approximate causal model \citep{p6331}. Few evaluations
of social world models compare forecasts with observed responses to assigned actions \citep{p12936}. Multi-agent
benchmarks compare interventional and factual error \citep{p12807} or predicted and realised consequences across
candidate actions \citep{p9371}. In Diplomacy, forecasters given every player's actions outperform those given
only their own \citep{p9782}. This comparison varies the information available to the forecaster.

What-If World scores paired videos under single-variable interventions using a vision-language judge
\citep{whatifworld2026}. A CARLA benchmark provides exact counterfactual references by replaying factual,
counterfactual and null versions of each scene with surrounding agents on fixed scripts \citep{drivingcf2026}.
Counterfactual JEPA evaluations measure $R^2$ against single-agent simulator outcomes \citep{cfwm2026}.
Our evaluation requires both reactive actors and counterfactual references for the mediated effect.

\paragraph{Mediation.}
Some models distinguish directly responsive state components from responses mediated by other actors, measuring
influence with a Jacobian \citep{p12825}. Others learn controllable and uncontrollable latent blocks
\citep{p9769}. These partitions guide model construction. We use mediation analysis
\citep{pearl2001direct,pearl2009causality} to construct evaluation targets.

Agent-specific effects quantify how much of an action's effect passes through a chosen set of agents
\citep{triantafyllou2024agent}. \citet{triantafyllou2025counterfactual} separate effects mediated by later
actions from those transmitted through state transitions and attribute them to agents or state variables.
They measure the mediated component with the ego action at its reference value. We measure it under the
ego plan and fix the other actors' decisions at their null values to measure the direct component. The
orderings agree in the absence of interaction between the ego action and the others' reactions. Both earlier
studies use a known causal model to explain decisions. We use simulator replay to score learned predictions.

\paragraph{Inverse dynamics and energy-based models.}
Inverse-dynamics objectives address representation collapse and action insensitivity in JEPAs
\citep{p3011,p3077,p3273}. They can preserve state dimensions affected by the ego's actions while discarding
dimensions outside its control \citep{p3273,p2924,p3077}, consistent with the limited improvement in reaction
capture observed here. Energy-based transition models use Langevin dynamics to sample next states \citep{p821}.
Our implementation combines denoising score matching \citep{p25} with annealed Langevin sampling \citep{p675}.

% =====================================================================================================================
\section{Decomposing the effect of an action}
\label{sec:protocol}

\paragraph{Setting.} An environment contains an ego agent, which we control, and a set of other actors. Each step is a
deterministic function $s_{t+1} = f(s_t, a_t, o_t, \varepsilon_t)$ of four inputs: the state $s_t$, the ego action
$a_t$, the other actors' decisions $o_t = \pi(s_t, \varepsilon_t)$, and exogenous noise $\varepsilon_t$. The
decisions $o_t$ are the full output of the others' decision rules. We observe $x_t = g(s_t)$. A plan
$a = (a_1,\dots,a_P)$ is a sequence of $P$ ego actions, after which the ego takes null actions up to the horizon
$H \ge P$. We write $\varnothing$ for the null plan.

\paragraph{Branches.} All three branches start from the same test state $s$ and share the same noise sequence
$\varepsilon_{1:H}$:
\begin{itemize}\setlength\itemsep{1pt}
\item the factual branch $\Fb(a)$ plays $a$, and the others decide as usual, $o_t = \pi(s_t,\varepsilon_t)$;
\item the null branch $\Nb$ plays $\varnothing$, and we record the others' decisions $o^{\Nb}_t$;
\item the frozen branch $\Zb(a)$ plays $a$, but overrides the others' decisions with the recorded ones, $o_t :=
  o^{\Nb}_t$.
\end{itemize}
For every horizon step and observed feature, we define
\begin{equation}
T = x^{\Fb(a)} - x^{\Nb},\qquad D = x^{\Zb(a)} - x^{\Nb},\qquad R = T - D .
\end{equation}
$T$ is the total effect. The direct (mechanical) effect $D$ includes every pathway outside the specified
decision outputs. The reaction $R$ includes pathways through those outputs, even when the ego changes a decision
by displacing the actor who makes it.

For a given seed, fixing the mediators at their null-branch values makes $D$ the unit-level natural (pure) direct
effect \citep{pearl2001direct} and $R$ the total indirect effect \citep{robins1992identifiability}. The identity
$T=D+R$ holds even when the components are correlated. In all three domains, reactions partly offset direct effects
(\cref{tab:groundtruth}).

\emph{Reactivity} controls how strongly other actors perceive the ego. \emph{Delay} $k$ determines when they
receive information about the ego's action. \emph{Ego strength} scales the action's mechanical effect.

\paragraph{Model effects.} To score a world model $M$, we roll it out twice from the same observed context: once under
plan $a$ and once under $\varnothing$. Its predicted effect is the difference,
$e = \bar{x}^{M}(a) - \bar{x}^{M}(\varnothing)$. For stochastic models, $\bar{x}^M$ is the mean over $S$ samples,
and samples are paired across the two plans. All metrics are computed on the \emph{others} group of features. This
group contains the other actors' states and, in the market, the book quantities and flow produced by other traders.
Features are in standardised units, and errors are pooled over states, candidate plans, horizon steps and features.

\paragraph{Effect metrics.}
\begin{itemize}\setlength\itemsep{1pt}
\item \textbf{Total-effect NMSE}, $\|e-T\|^2/\|T\|^2$, divides squared error in the unit-level effects
  (as in PEHE, \citealp{hill2011bayesian,shalit2017estimating}) by true effect energy. Predicting zero scores 1.
\item \textbf{Capture coefficients}, $(\alpha,\beta)=\arg\min_{\alpha,\beta}\|e-\alpha D-\beta R\|^2$, measure the
  weights of the direct and reaction components in a least-squares fit without an intercept. They are unrestricted.
  Predicting $T$ gives $(1,1)$ and predicting zero gives $(0,0)$.
\item \textbf{Reaction NMSE} ($E_R$, pre-registered primary outcome) divides squared total-effect error by reaction energy:
  \[
    E_R = \frac{\|(e-D)-R\|^2}{\|R\|^2} = \frac{\|e-T\|^2}{\|R\|^2}.
  \]
  Predicting $D$ scores 1. Predicting zero scores $\|T\|^2/\|R\|^2$.
\end{itemize}
Both error measures score the total predicted effect. For example, an error in gap size contributes to $E_R$ even
if the model predicts the following driver's braking correctly. Errors in the two components can also cancel.
The measures differ only in their denominators and eligible horizon steps.

We compare two rankings of the same set of models (for example, by realism and by $E_R$) using Kendall's rank
correlation $\tau$, in its tie-corrected form (known as tau-b). Each pair of models is \emph{concordant} if both
rankings order it the same way, \emph{discordant} if they order it oppositely, and \emph{tied} if either ranking
gives the two models equal rank. Let $n_c$ be the number of concordant pairs, $n_d$ the number of discordant pairs,
$t_1$ the number of pairs tied in the first ranking but not the second, and $t_2$ the number tied in the second
ranking but not the first. Then
\[
  \tau = \frac{n_c-n_d}{\sqrt{(n_c+n_d+t_1)(n_c+n_d+t_2)}}.
\]
Positive values indicate more concordant pairs, negative values more discordant pairs, and zero equal counts.

Within each domain, seed and reactivity level, models share test states and target energies. Their rankings on the two measures are nearly identical
(Kendall $\tau\geq0.96$ in every group). The capture coefficients summarise predictions across test cases and
cannot identify a model's internal mechanism.

For stochastic models, we subtract the estimated Monte Carlo variance of $e$,
$\sum_j \mathrm{var}_s(d_{s,j})/S$, from the squared error, where $d_s$ is the paired sample difference.
We floor the corrected error at zero and omit features with no true effect. Each metric excludes steps at which
its target energy falls below $10^{-8}$ of its horizon mean.

\paragraph{In-span and residual error.} The least-squares residual $u=e-\alpha D-\beta R$ is orthogonal to both
components. Before the sampling correction, total-effect NMSE therefore equals the sum of the \emph{in-span} error
$\|(\alpha-1)D+(\beta-1)R\|^2/\|T\|^2$ and the \emph{residual} error $\|u\|^2/\|T\|^2$. The first term measures
error in the fitted weights. The second includes errors in timing, actor identity and effect size across cases
that two shared weights cannot represent. We report residual error as corrected total-effect NMSE minus in-span error.

\paragraph{Realism metrics.} We compare the effect metrics with three standard realism criteria, all computed on
held-out worlds:
\begin{itemize}\setlength\itemsep{1pt}
\item \emph{fact NMSE}: one-step teacher-forced error, which is also the validation loss used for model selection;
\item \emph{ADE}$_8$: 8-step open-loop error under the logged actions;
\item \emph{W1}: the Wasserstein-1 distance between 32-step closed-loop model rollouts and true rollouts, scaled by the
  true standard deviation and averaged over a set of domain summary statistics.
\end{itemize}

\paragraph{Decision metrics.} To check whether effect errors matter for planning, we rank 8 candidate plans for each
state by the domain objective (ego energy gain, implementation shortfall, or driving return), once under the model and
once under the truth. We report the Spearman rank correlation between the two rankings and the normalised regret of
the plan the model would choose.

% =====================================================================================================================
\section{Experiments}
\label{sec:testbed}

\paragraph{Domains.} All three simulators are vectorised in PyTorch and take their noise as an explicit input. We test
that each satisfies $T=D+R$ to numerical precision.

\textbf{Arena.} Sixteen actors move in a 2-D box with momentum, repulsion and harvestable resource nodes. The ego moves
and emits a radial pulse that pushes nearby actors; this push is its mechanical effect. The other actors are chasers,
avoiders and gatherers, which steer towards or away from where they expect the ego to be.

\textbf{Market.} The limit-order book aggregates depth at 10 price levels on each side. Market makers adjust
quotes for inventory and recent flow. Poisson noise traders exhibit clustered activity, fundamentalists trade
towards a hidden value, and momentum traders follow signed flow. The ego submits signed market orders.
Reactivity and delay govern how other traders perceive ego-induced changes in flow, inventory and volatility.
Price impact is concave (exponent 0.93) and partly transient. Returns have excess kurtosis of 2.7.

\textbf{Traffic.} Twenty-four vehicles travel on a three-lane ring road under the intelligent driver model
\citep{treiber2000congested} and MOBIL lane-change rules \citep{kesting2007mobil}. Vehicles have heterogeneous
desired speeds, acceleration noise and random slowdowns. The ego controls its acceleration and lane-change intent.
Occupying a gap is its only direct effect on other vehicles.

Across domains and reactivity levels, reaction energy ranges from 30\% to 90\% of total-effect energy.
The direct and reaction components have a negative cross term in every setting (\cref{tab:groundtruth}).
\Cref{app:domains} gives the simulator specifications.

\begin{table}[t]
\centering
\caption{Direct and reaction energies relative to total-effect energy on other actors' features (main-grid means
over runs). Since $T=D+R$, each row satisfies $\|D\|^2/\|T\|^2+\|R\|^2/\|T\|^2+\mathrm{cross}=1$ up to rounding,
where $\mathrm{cross}=2\langle D,R\rangle/\|T\|^2$. A negative cross term indicates partial cancellation, so a
component can have more energy than the total effect.}
\label{tab:groundtruth}
\small
\begin{tabular}{llccc}
\toprule
domain & react. & $\|D\|^2/\|T\|^2$ & $\|R\|^2/\|T\|^2$ & cross \\
\midrule
Arena & 0.25 & 1.27 & 0.30 & -0.57 \\
 & 0.5 & 1.19 & 0.39 & -0.58 \\
 & 1 & 0.96 & 0.61 & -0.56 \\
Market & 0.25 & 0.73 & 0.73 & -0.46 \\
 & 0.5 & 0.70 & 0.75 & -0.45 \\
 & 1 & 0.62 & 0.76 & -0.38 \\
Traffic & 0.25 & 0.42 & 0.75 & -0.17 \\
 & 0.5 & 0.37 & 0.83 & -0.21 \\
 & 1 & 0.33 & 0.90 & -0.23 \\
\bottomrule

\end{tabular}
\end{table}

\paragraph{Model families.} All seven families share one backbone, an entity-token transformer. Each actor is
represented by one token, built from its dynamic features over the $C$ context steps, its static type features, the
context and current ego actions, and an index embedding. One global token is added, and pre-LN attention runs across
the tokens. Every model predicts the standardised one-step change (delta) in the dynamic features. The families differ
in how they model this delta:
\begin{itemize}\setlength\itemsep{1pt}
\item \textbf{Det}: deterministic regression with an MSE loss.
\item \textbf{AR}: a categorical distribution per feature over quantile bins, sampled autoregressively over features.
\item \textbf{Diffusion}: DDPM \citep{ho2020denoising} over per-entity delta tokens.
\item \textbf{EBM}: an energy defined as a sum of per-token denoiser terms, trained by denoising score matching
  \citep{p25} and sampled with annealed Langevin dynamics \citep{p675}.
\item \textbf{RSSM}: a recurrent state-space model with a single stochastic latent
  \citep{hafner2019learning,hafner2025mastering}, an entity encoder and a per-entity decoder.
\item \textbf{JEPA}: per-entity latent prediction in representation space, with a stop-gradient target and the SIGReg
  isotropy regulariser \citep{p3031}, plus a decoder trained on detached latents.
\item \textbf{JEPA+IDM}: JEPA with an added inverse-dynamics head that predicts the ego action from consecutive
  latents.
\end{itemize}
Each family comes in three sizes, s, m and l, with widths 64/128/256 and 2/3/4 layers. Models range from 0.1M to 7M
parameters (\cref{app:models}).

\paragraph{Training.} Each domain provides 512 worlds of 200 steps each. Independent randomisation of ego actions
at each step under a common sampling distribution gives unconfounded training logs. We train each model for 20k AdamW steps with batch size 256 and cosine decay.
We select each run's checkpoint by its one-step loss on that run's validation worlds. We tuned each family's
learning rate and sampler on a held-out seed, also using only one-step validation loss and never an effect metric.

\paragraph{Experimental grids.}
\begin{itemize}\setlength\itemsep{1pt}
\item The \emph{main} grid crosses 7 families $\times$ 3 sizes $\times$ reactivity $\{0.25, 0.5, 1\}$ $\times$ 3
  seeds in each domain, with context $C=4$ and delay $k=2$ (\nMain{} models).
\item The \emph{mechanism} grid crosses Det, AR, JEPA and RSSM with context $C\in\{1,4,16\}$ and delay
  $k\in\{0,2,4\}$.
\item The \emph{effect-size} grid crosses all families with ego strength from 0.1 to 2 times the base.
\end{itemize}
The main text reports the main grid. Results from the mechanism and effect-size grids are in \cref{app:extra}.
In total we trained \nRuns{} models. Each is evaluated on 256 test states, with 8 candidate plans of length $P=4$, a
horizon of $H=16$, and 16 samples for stochastic families.

\paragraph{Pre-registration.} Before training, we specified the hypotheses, primary outcome ($E_R$), tests and
decision thresholds. The plan covers five analyses on seeds 0--2: the association between realism rank and
$E_R$, direct and reaction capture and error over the horizon, context length and perception delay, inverse
dynamics in JEPA, and reaction capture across action strengths. The last three are reported in \cref{app:extra}.
Other analyses are exploratory.
All \nFallback{} divergent runs completed on the single permitted retry at one-third of the tuned learning rate.
We excluded no runs. \Cref{app:prereg} documents protocol amendments and the sampling deviation.

% =====================================================================================================================
\section{Results}
\label{sec:results}

\begin{figure*}[t]
\centering
\includegraphics[width=\textwidth]{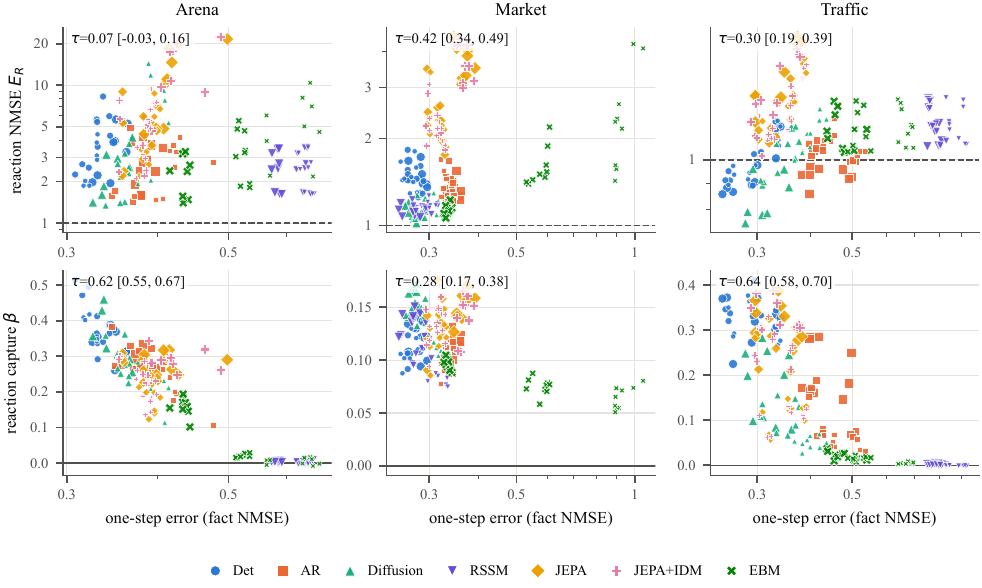}
\caption{One-step prediction error versus effect metrics for \nMain{} main-grid models. Marker size indicates
model size. \textbf{Top} (pre-registered): reaction NMSE $E_R$. The dashed line marks
$e=D$. Each panel reports Kendall $\tau$ between $E_R$ and mean realism rank within reactivity level, with a
95\% bootstrap interval. \textbf{Bottom} (exploratory): reaction capture $\beta$.}
\label{fig:h1}
\end{figure*}

\begin{table}[t]
\centering
\caption{Kendall $\tau$ between a model's realism rank and its error in predicting the effect on other actors, with
all \nSeedsAll{} seeds pooled (378 models per domain). The interval is a 95\% bootstrap interval that resamples whole
seeds. The range gives the lowest and highest $\tau$ within a single seed. The last two
$E_R$ rows give the mean of the six within-seed values and $\tau$ on the replication seeds 3--5 alone.}
\label{tab:tau}
\small
\setlength{\tabcolsep}{4pt}
\begin{tabular}{lccc}
\toprule
 & arena & market & traffic \\
\midrule
\multicolumn{4}{l}{\emph{Reaction NMSE ($E_R$)}} \\
\quad $\tau$ & \tauAllArena{} & \tauAllMarket{} & \tauAllTraffic{} \\
\quad interval & \tauAllClusArena{} & \tauAllClusMarket{} & \tauAllClusTraffic{} \\
\quad range over seeds & \tauAllRangeArena{} & \tauAllRangeMarket{} & \tauAllRangeTraffic{} \\
\quad mean within seed & \tauAllMeanArena{} & \tauAllMeanMarket{} & \tauAllMeanTraffic{} \\
\quad seeds 3--5 only & \tauNewArena{} & \tauNewMarket{} & \tauNewTraffic{} \\
\midrule
\multicolumn{4}{l}{\emph{Total-effect NMSE}} \\
\quad $\tau$ & \tauTotAllArena{} & \tauTotAllMarket{} & \tauTotAllTraffic{} \\
\quad interval & \tauTotAllClusArena{} & \tauTotAllClusMarket{} & \tauTotAllClusTraffic{} \\
\quad range over seeds & \tauTotAllRangeArena{} & \tauTotAllRangeMarket{} & \tauTotAllRangeTraffic{} \\
\bottomrule
\end{tabular}
\end{table}

\subsection{Realism and error in the effect on other actors}
\label{sec:h1}

\begin{table}[t]
\centering
\caption{Realism metrics on held-out worlds: family means on the main grid, seeds 0--2 (27 models per cell). Lower
is better for all three.}
\label{tab:realism}
\small
\setlength{\tabcolsep}{4pt}
\begin{tabular}{lccccccccc}
\toprule
 & \multicolumn{3}{c}{arena} & \multicolumn{3}{c}{market} & \multicolumn{3}{c}{traffic} \\
\cmidrule(lr){2-4}\cmidrule(lr){5-7}\cmidrule(lr){8-10}
family & fact & ADE$_8$ & W1 & fact & ADE$_8$ & W1 & fact & ADE$_8$ & W1 \\
\midrule
Det & 0.34 & 0.34 & 0.22 & 0.28 & 0.63 & 0.84 & 0.30 & 0.33 & 0.11 \\
AR & 0.39 & 0.35 & 0.17 & 0.34 & 0.75 & 4.64 & 0.45 & 0.38 & 0.24 \\
Diffusion & 0.37 & 0.36 & 0.16 & 0.29 & 0.58 & 0.21 & 0.35 & 0.35 & 0.05 \\
RSSM & 0.62 & 0.43 & 0.28 & 0.29 & 0.61 & 0.36 & 0.81 & 0.55 & 0.30 \\
JEPA & 0.40 & 0.37 & 0.26 & 0.33 & 0.72 & 1.38 & 0.34 & 0.37 & 0.18 \\
JEPA+IDM & 0.40 & 0.37 & 0.25 & 0.33 & 0.72 & 1.24 & 0.34 & 0.37 & 0.18 \\
EBM & 0.53 & 0.39 & 0.23 & 0.61 & 1.39 & 62.97 & 0.55 & 0.44 & 0.43 \\
\bottomrule

\end{tabular}
\end{table}

\begin{table}[t]
\centering
\caption{Kendall $\tau$ between realism rank and each outcome, main grid, seeds 0--2 (189 models per domain). Ranks
are computed within reactivity level. Each $\tau$ is signed so that a positive value means more realistic models do
better on that outcome (lower error or regret, higher capture or Spearman). Brackets give 95\% bootstrap intervals.
Only the $E_R$ row is pre-registered.}
\label{tab:tausummary}
\small
\setlength{\tabcolsep}{4pt}
\begin{tabular}{lccc}
\toprule
 & arena & market & traffic \\
\midrule
\multicolumn{4}{l}{\emph{Effect on other actors}} \\
\quad reaction NMSE $E_R$ (primary) & $0.07$ {\scriptsize[$-0.03$, $0.16$]} & $0.42$ {\scriptsize[$0.34$, $0.49$]} & $0.30$ {\scriptsize[$0.19$, $0.39$]} \\
\qquad range over reactivity levels & $0.06$ to $0.07$ & $0.40$ to $0.43$ & $0.25$ to $0.36$ \\
\qquad excluding retried runs & $0.06$ {\scriptsize[$-0.03$, $0.15$]} & $0.42$ {\scriptsize[$0.34$, $0.48$]} & $0.32$ {\scriptsize[$0.21$, $0.41$]} \\
\quad total-effect NMSE & $0.07$ {\scriptsize[$-0.02$, $0.17$]} & $0.43$ {\scriptsize[$0.36$, $0.51$]} & $0.33$ {\scriptsize[$0.21$, $0.42$]} \\
\quad residual error & $-0.17$ {\scriptsize[$-0.26$, $-0.06$]} & $0.30$ {\scriptsize[$0.25$, $0.37$]} & $-0.49$ {\scriptsize[$-0.55$, $-0.41$]} \\
\quad direct capture $\alpha$ & $0.64$ {\scriptsize[$0.56$, $0.69$]} & $0.04$ {\scriptsize[$-0.07$, $0.15$]} & $0.65$ {\scriptsize[$0.58$, $0.70$]} \\
\quad reaction capture $\beta$ & $0.62$ {\scriptsize[$0.55$, $0.67$]} & $0.28$ {\scriptsize[$0.17$, $0.38$]} & $0.64$ {\scriptsize[$0.58$, $0.70$]} \\
\multicolumn{4}{l}{\emph{Effect on the ego}} \\
\quad total-effect NMSE & $0.07$ {\scriptsize[$-0.03$, $0.17$]} & $0.40$ {\scriptsize[$0.32$, $0.48$]} & $0.24$ {\scriptsize[$0.11$, $0.33$]} \\
\multicolumn{4}{l}{\emph{Decisions}} \\
\quad regret & $0.47$ {\scriptsize[$0.39$, $0.52$]} & $0.47$ {\scriptsize[$0.40$, $0.54$]} & $0.61$ {\scriptsize[$0.53$, $0.67$]} \\
\quad plan-ranking Spearman & $0.52$ {\scriptsize[$0.45$, $0.57$]} & $0.47$ {\scriptsize[$0.41$, $0.54$]} & $0.58$ {\scriptsize[$0.50$, $0.65$]} \\
\bottomrule

\end{tabular}
\end{table}

\begin{table}[t]
\centering
\caption{Effect and decision metrics: family means on the main grid, seeds 0--2 (27 models per cell). $\alpha$ and
$\beta$ are 1 for a prediction equal to the true effect. For $E_R$, total-effect NMSE and its residual part, lower is
better; predicting no effect scores 1 on total-effect NMSE. Regret is the normalised regret of the plan the model
would choose (lower is better). Spearman is the rank correlation between the model's and the true ranking of the 8
candidate plans (higher is better). \emph{Random choice} gives the expected regret and Spearman of picking or ranking
the 8 candidates uniformly at random. Bold marks the best family in each domain.}
\label{tab:outcomes}
\small
\setlength{\tabcolsep}{4pt}
\begin{tabular}{llccccccc}
\toprule
 & & \multicolumn{5}{c}{effect on other actors} & \multicolumn{2}{c}{decisions} \\
\cmidrule(lr){3-7}\cmidrule(lr){8-9}
domain & family & $\alpha$ & $\beta$ & $E_R$ & total & residual & regret & Spearman \\
\midrule
\multirow{8}{*}{arena} & Det & \textbf{0.54} & \textbf{0.36} & 3.86 & 1.49 & 1.24 & \textbf{0.30} & \textbf{0.50} \\
 & AR & 0.42 & 0.27 & 2.81 & 1.09 & 0.71 & 0.36 & 0.40 \\
 & Diffusion & 0.47 & 0.28 & 3.78 & 1.41 & 1.08 & 0.37 & 0.39 \\
 & RSSM & 0.00 & 0.00 & \textbf{2.54} & \textbf{1.02} & \textbf{0.02} & 0.44 & 0.17 \\
 & JEPA & 0.41 & 0.25 & 7.28 & 2.76 & 2.38 & 0.47 & 0.15 \\
 & JEPA+IDM & 0.43 & 0.25 & 7.59 & 2.91 & 2.53 & 0.47 & 0.15 \\
 & EBM & 0.11 & 0.06 & 3.75 & 1.46 & 0.64 & 0.42 & 0.23 \\
 & \emph{random choice} & -- & -- & -- & -- & -- & 0.52 & 0.00 \\
\midrule
\multirow{8}{*}{market} & Det & 0.22 & 0.12 & 1.48 & 1.14 & 0.44 & 0.36 & 0.24 \\
 & AR & \textbf{0.23} & 0.11 & 1.37 & 1.06 & 0.35 & 0.45 & 0.11 \\
 & Diffusion & 0.21 & \textbf{0.14} & \textbf{1.13} & \textbf{0.87} & 0.18 & \textbf{0.22} & \textbf{0.54} \\
 & RSSM & 0.14 & 0.11 & 1.15 & 0.89 & \textbf{0.13} & 0.39 & 0.21 \\
 & JEPA & 0.22 & \textbf{0.14} & 2.80 & 2.12 & 1.44 & 0.45 & 0.09 \\
 & JEPA+IDM & 0.22 & \textbf{0.14} & 2.71 & 2.06 & 1.38 & 0.46 & 0.08 \\
 & EBM & 0.11 & 0.08 & 1.74 & 1.34 & 0.51 & 0.40 & 0.18 \\
 & \emph{random choice} & -- & -- & -- & -- & -- & 0.49 & 0.00 \\
\midrule
\multirow{8}{*}{traffic} & Det & \textbf{0.57} & \textbf{0.33} & \textbf{1.00} & \textbf{0.84} & 0.45 & \textbf{0.15} & \textbf{0.55} \\
 & AR & 0.20 & 0.12 & 1.03 & 0.88 & 0.14 & 0.21 & 0.36 \\
 & Diffusion & 0.14 & 0.12 & 1.01 & 0.86 & 0.08 & 0.19 & 0.39 \\
 & RSSM & 0.00 & 0.00 & 1.18 & 1.00 & \textbf{0.01} & 0.34 & 0.13 \\
 & JEPA & 0.38 & 0.23 & 1.32 & 1.11 & 0.57 & 0.21 & 0.37 \\
 & JEPA+IDM & 0.38 & 0.24 & 1.29 & 1.09 & 0.55 & 0.22 & 0.37 \\
 & EBM & 0.01 & 0.01 & 1.16 & 0.98 & \textbf{0.01} & 0.25 & 0.31 \\
 & \emph{random choice} & -- & -- & -- & -- & -- & 0.40 & 0.00 \\
\bottomrule

\end{tabular}
\end{table}

A model's realism rank is the mean of its ranks on fact NMSE, ADE$_8$ and W1 (\cref{tab:realism}), computed within
its reactivity level. \Cref{tab:tausummary} gives Kendall $\tau$ between this rank and every outcome we measure, and
\cref{tab:outcomes} gives the family means behind these correlations.

The pre-registered primary analysis (\cref{fig:h1}, top) correlates realism rank with $E_R$ on seeds 0--2. In all
three domains, $\tau$ is below the pre-registered threshold of 0.5. It is near zero in arena and moderate in market
and traffic, where the intervals exclude zero. The result is similar at every reactivity level, without the runs that
needed a lower learning rate, and with total-effect NMSE in place of $E_R$. Among the individual realism metrics, the
largest $\tau$ is 0.51, for ADE$_8$ in the market.

\paragraph{Decision quality (exploratory).} In every domain, realism is more strongly associated with regret and plan ranking
than with effect error, although only slightly in the market (\cref{tab:tausummary}). The two kinds of metric can disagree. In arena, RSSM has lower
total-effect NMSE than Det but higher regret (\cref{tab:outcomes}), because it predicts almost no effect and so
cannot rank plans.

\paragraph{Uncertainty and replication.} The intervals above resample models within reactivity levels. They
describe variation across families, sizes and seeds for fixed simulators. Each seed independently determines
training, validation and test worlds, evaluation states and model initialisation. We repeated the main grid on
seeds 3--5 outside the pre-registration (\nExtraRuns{} models). \Cref{tab:tau} reports $\tau$ on these seeds alone,
pooled over all \nSeedsAll{} seeds with intervals from resampling whole seeds, and averaged within seeds. Every
estimate shows the same ordering across domains.

\paragraph{Effects on the ego.} Realism rank is only weakly associated with error in the effect on the ego's own
features in arena, and more strongly in market and traffic (\cref{tab:tausummary}).

\begin{table}[t]
\centering
\caption{Pre-registered tests of direct versus reaction capture, main grid, seeds 0--2 (189 models per domain).
Sign tests are one-sided. The mean over seeds (exploratory) averages $\alpha-\beta$ over the 63 models of each seed
and domain, using all \nSeedsAll{} seeds, with a 95\% $t$-interval over seeds.}
\label{tab:h2}
\small
\setlength{\tabcolsep}{4pt}
\begin{tabular}{lccc}
\toprule
 & arena & market & traffic \\
\midrule
models with $\alpha>\beta$ & 168/189 & 185/189 & 128/189 \\
\quad median $\alpha-\beta$ & $0.15$ & $0.07$ & $0.07$ \\
\quad sign test $p$ & $6\times10^{-30}$ & $7\times10^{-50}$ & $6\times10^{-7}$ \\
\quad mean $\alpha-\beta$ over seeds & \abGapArena{} {\scriptsize\abGapciArena{}} & \abGapMarket{} {\scriptsize\abGapciMarket{}} & \abGapTraffic{} {\scriptsize\abGapciTraffic{}} \\
models with higher error on & & &  \\
\quad reaction-dominated steps & 157/189 & 189/189 & 104/189 \\
\quad sign test $p$ & $3\times10^{-21}$ & $1\times10^{-57}$ & $0.095$ \\
\bottomrule

\end{tabular}
\end{table}

\begin{figure*}[t]
\centering
\includegraphics[width=\textwidth]{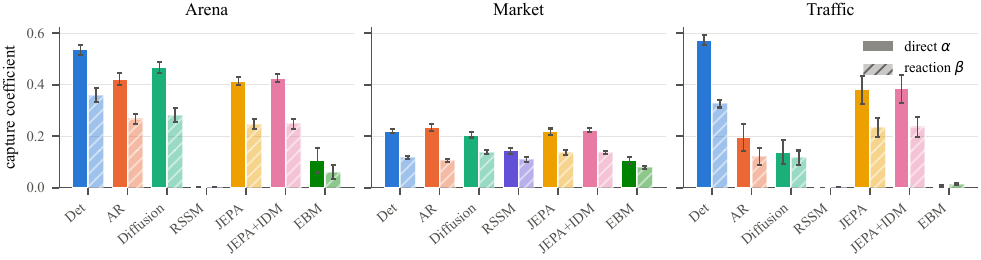}
\caption{Direct ($\alpha$, solid) and reaction ($\beta$, hatched) capture on other actors' features.
Bars show main-grid means with 95\% intervals over 27 models. RSSM and EBM capture little of either component in
arena and traffic.}
\label{fig:capture}
\end{figure*}

\subsection{Direct and reaction capture}

Direct capture $\alpha$ exceeds reaction capture $\beta$ for most models in every domain (\cref{fig:capture},
\cref{tab:h2}). Models that share a seed share their data and test states, so the sign tests may overstate the
evidence. As an exploratory check that counts each seed once, we averaged $\alpha-\beta$ within each seed. The mean
over seeds is positive in every domain, and its interval excludes zero.

Effect error is also higher on reaction-dominated steps than on direct-dominated steps for most models in arena and
for every model in market. In traffic the difference is not significant; there, the reaction dominates nearly every
step after the delay.

The deterministic transformer (Det) is the most realistic family in every domain. It captures about half of the
direct effect and a third of the reaction in arena and traffic, but only about a fifth and an eighth in the market
(\cref{tab:outcomes}). There, a single ego order moves the book and the other traders' flow only slightly, while the
other traders submit many orders of their own at every step. The ego's effect is therefore a small signal against
this background activity, and a model trained to predict the next state is likely to learn little about it.

\subsection{Effect error by family and horizon (exploratory)}
\label{sec:where}

\begin{figure*}[t]
\centering
\includegraphics[width=\textwidth]{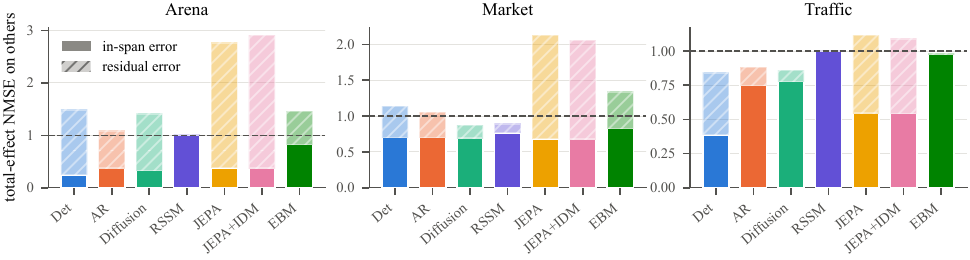}
\caption{Family means for total-effect NMSE on other actors' features. Solid bars show error within the span of
the direct and reaction effects. Hatched bars show residual error. The dashed line marks the zero-effect baseline.}
\label{fig:decomp}
\end{figure*}

\begin{figure*}[t]
\centering
\includegraphics[width=\textwidth]{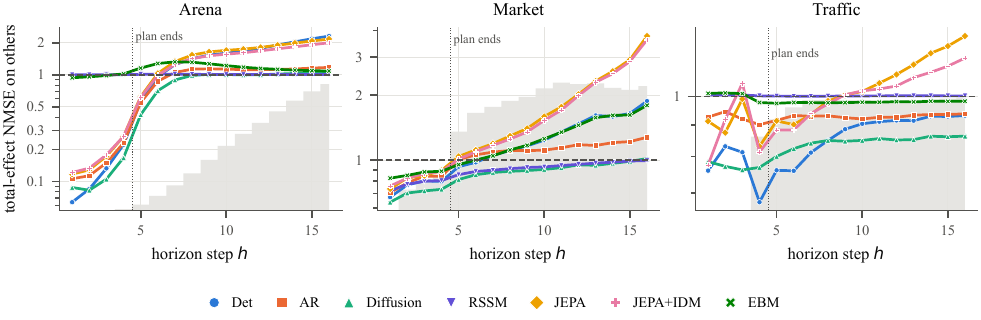}
\caption{Total-effect NMSE on other actors' features by horizon step (size m, reactivity 1, delay 2, three
seeds). Shading shows the ratio of reaction energy to total-effect energy. The dashed line marks the zero-effect
baseline. The plan ends at step 4.}
\label{fig:horizon}
\end{figure*}

In arena and traffic, more realistic models capture more of both the direct effect and the reaction. In the market,
realism has almost no association with direct capture and only a modest one with reaction capture
(\cref{tab:tausummary}; \cref{fig:h1}, bottom). \Cref{fig:decomp} separates errors in the fitted weights from
residual error.

\paragraph{Inert models.} RSSM and EBM predict little effect on other actors in arena and traffic
($\alpha,\beta\le0.11$; \cref{tab:outcomes}). RSSM's total-effect NMSE is close to the zero-effect baseline of 1 in
both domains, as is EBM's in traffic. This gives RSSM the lowest error in arena. In market, RSSM's capture
coefficients are closer to those of the more responsive families, and its total-effect NMSE is second only to
diffusion's.

\paragraph{Residual error.} In arena, the more responsive families have in-span errors of 0.25--0.38
(\cref{fig:decomp}). For Det, diffusion and both JEPAs, the residual alone exceeds the energy of the true effect
(residual above 1 in \cref{tab:outcomes}). Det captures both components, but its residual makes up most of its
total-effect NMSE. RSSM captures little of either, and its residual is close to zero.

More realistic models have larger residuals in arena and traffic, which offsets their better capture. In market,
the association is reversed (\cref{tab:tausummary}). Over 16 steps, no family beats the zero-effect baseline in
arena. In traffic, Det, diffusion and AR do (total-effect NMSE 0.84--0.88), and EBM only matches it.

\paragraph{Error over the horizon.} During the plan ($h\le4$), direct effects dominate. Det and diffusion achieve
total-effect NMSE of 0.06--0.25 in arena (\cref{fig:horizon}). After the plan ends, reactions dominate and the model's
rollouts under the two plans diverge faster than the simulator's. Error exceeds 1 by $h\approx7$ and continues
to grow for Det and the JEPA models. The sample-averaged stochastic models (diffusion and AR) level off near 1.

% =====================================================================================================================
\FloatBarrier
\section{Discussion}

\paragraph{Model selection.} In arena, squared effect error favours RSSM over Det even though RSSM predicts
little response to the ego. Det captures more of the direct effect and reaction but accumulates larger residual
errors. One-step error, ADE and W1 do not distinguish these behaviours. When counterfactual replay is available,
direct and reaction capture can complement realism scores in model selection.

\paragraph{Predicting reactions.} Reactions can be delayed, partly offset direct effects and depend on latent
intentions that the model must infer from context. Errors grew after the ego plan ended, as reactions came to dominate the total effect.

\paragraph{Limitations.} Randomised ego actions identify the average total effect. The unit-level decomposition
also requires the simulator's decision rules, a choice of mediators and shared noise across branches. A real-world
intervention such as randomised trading would identify only the total effect.

Each test state has one future noise sequence. Even a model that predicts the conditional mean effect exactly
can differ from that realisation. This variation may contribute to the residual in \cref{sec:where}. Repeated
simulator noise draws per test case would separate it from model error. Our sampling correction covers only
noise from the model's own samples.

The simulators use hand-written decision rules. Learned or adaptive actors may be harder to predict. Larger
models or more data could improve capture beyond the fixed 20k-step budget, although the association between
model size and $\beta$ was modest (Spearman 0.29--0.38). We tested three realism metrics. The exploratory
explanation in \cref{sec:where} requires independent replication. The uncertainty estimates in \cref{sec:h1}
cover models and seeds within three fixed simulators and do not quantify variation across environments.

\section{Conclusion}

We trained world models from seven families in three multi-actor domains (an arena, a limit-order market and
multi-lane traffic) and compared each model's realism with how accurately it predicts the effects of the ego's
actions on other actors. Across six seeds, realism was almost unrelated to total-effect error in arena and only
moderately related in market and traffic. Most families captured more of the direct effect than of the reaction. In arena and traffic,
some models captured both components but accumulated substantial residual error, while RSSM and EBM predicted
little response. Separating direct and reaction effects, together with the capture coefficients, distinguishes these
outcomes.

\section*{Impact statement}
Evaluating reactions in learned market and traffic simulators may help identify planners that rely on unrealistic
responses from other actors. All experiments used simulated data exclusively.

\section*{AI use statement}
AI assistants were used to draft the text of this paper and to write the code for the simulators, models, training
and analysis.

\bibliographystyle{plainnat}
\bibliography{refs}

% =====================================================================================================================
\newpage
\appendix

\section{Domain specifications}
\label{app:domains}

\begin{table}[h]
\centering
\caption{Domains: observation layout (flat feature counts by group), ego action, objective and realism statistics.}
\small
\begin{tabular}{p{1.6cm}p{4.4cm}p{3.6cm}p{5.2cm}}
\toprule
domain & observation (ego / others / global / static) & ego action & objective; realism statistics \\
\midrule
Arena & 156 (5 / 75 / 4 / 72): per actor position, velocity, energy; node stocks; types and node positions static
& 3: own acceleration $(a_x,a_y)$ and radial pulse strength; ego strength 3, noise scale 0.1
& ego energy gain; speed, nearest-neighbour distance, energy change, distance to nearest node \\
Market & 39 (4 / 23 / 12 / 0): depth near the mid, mid returns, spread, signed flow; ego volume, P\&L, inventory and cash; MM-quoted
depth and others' volume in ``others''
& 1: signed market-order size
& minus implementation shortfall; return kurtosis, $|r|$ autocorrelation, spread, trade-sign autocorrelation, depth \\
Traffic & 216 (6 / 138 / 0 / 72): per vehicle ring position (sin, cos), lane, speed, acceleration, gap ahead;
ego flag, desired speed and time headway static
& 2: acceleration, lane-change intent
& speed $-$ comfort $-$ lane-change $-$ contact penalty; speed, headway, acceleration, lane-change and near-collision
rate \\
\bottomrule
\end{tabular}
\end{table}

\paragraph{Reactivity and delay.} Each domain implements reactivity $r$ and delay $k$ differently.
\begin{itemize}\setlength\itemsep{1pt}
\item \emph{Arena.} The others' decision is $b = \mathrm{clip}(\text{base} + r\cdot\text{react})$. The \emph{react}
  term steers towards or away from the ego's anticipated position, computed from the configuration $k$ steps earlier.
\item \emph{Market.} The state carries a shadow market in which the ego never traded. The others perceive each public
  signal (mid, flow, inventory proxy, volatility) as its shadow value plus $r$ times the ego-caused difference, as it
  was $k$ steps earlier.
\item \emph{Traffic.} Every quantity in the IDM and MOBIL rules that involves surrounding vehicles is computed both
  with and without the ego, and the two are blended with weight $r$. The ego is perceived at a constant-speed
  extrapolation of its state $k$ steps earlier.
\end{itemize}
In arena and market, $R\neq0$ even at $r=0$, because the others respond to states that our action moved mechanically.
In traffic, $R=0$ at $r=0$ by construction. The ego also never displaces other vehicles; a collision from behind is
instead penalised in the objective. The direct effect on the others' observations is therefore gap occupancy only.

\section{Model details}
\label{app:models}

Sizes s/m/l use widths 64/128/256 and 2/3/4 backbone layers. Parameter counts at size m in the arena are: Det 0.71M,
AR 0.85M, diffusion 1.11M, EBM 1.11M, JEPA 1.07M, JEPA+IDM 1.12M and RSSM 1.61M. Size l spans 3.4--7.0M.

Learning rates are $10^{-3}$ for Det, AR and diffusion, and $3\cdot10^{-4}$ for the others. RSSM uses a latent of
size 64 and KL weight 0.1. EBM samples with annealed Langevin dynamics, using 100 steps over 20 noise levels. AR places
its outer bin edges at the 0.1\% and 99.9\% quantiles. All models use AdamW (weight decay 0.01), 3\% warm-up, cosine
decay to 5\%, gradient clipping at 1.0 and mixed precision.

On the tuning seed, RSSM and EBM had higher one-step error (0.54--0.63) than the other families (0.31--0.37)
under the same training budget.

\section{Pre-registration and analysis changes}
\label{app:prereg}

We pre-registered the study before training. Before seeing model results, we amended the frozen branch to hold
all other actors' decisions at their null-branch values and set reactivity to $\{0.25,0.5,1\}$ because higher
values require extrapolation in traffic.

After two disclosed pilot runs, we further changed the model backbone, the JEPA
target update and the arena dial settings. We tuned each family using validation prediction loss. We specified the
analysis as Kendall's $\tau$ with bootstrap intervals and fixed-effect OLS with HC1 errors. The horizon comparison and
the analyses of inverse dynamics and action strength were also specified before the main-grid results were examined.

All divergent runs completed after one retry at one-third of the learning rate. We repeated nine RSSM runs
that exhausted GPU memory with fewer concurrent runs per GPU and identical model settings. We used 16 stochastic
samples per model instead of the eight specified to reduce Monte Carlo noise. The error decomposition and other
analyses outside the plan are exploratory.

The additional main-grid runs on seeds 3--5 used the same settings and retry rules. They appear only in the
replication analysis (\cref{sec:h1}). All pre-registered tests use seeds 0--2.

\section{Additional results}
\label{app:extra}

\begin{figure}[h]
\centering
\includegraphics[width=\textwidth]{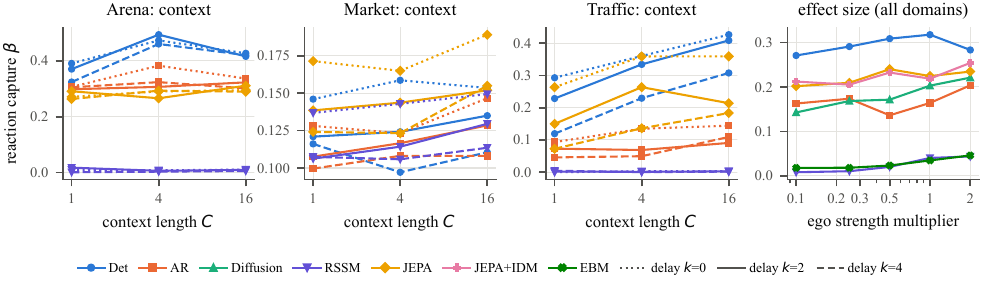}
\caption{Context, perception delay and ego-strength results. The pre-registered context analysis uses $E_R$; this
figure also shows reaction capture $\beta$. Line style shows the perception delay $k$. Context helps reaction capture
only in traffic. Right: $\beta$ against the ego-strength multiplier, averaged over domains and seeds.}
\label{fig:mech}
\end{figure}

\paragraph{Context length, inverse dynamics and action strength.} These pre-registered analyses use the mechanism
and effect-size grids (\cref{fig:mech}).

\emph{Context length.} Longer context does not reduce $E_R$ in the pooled analysis. The slope in
$\log C$ is $+0.035$ [$-0.012$, 0.083], and the interaction with delay is $+0.010$ [$-0.021$, 0.040]. Context helps
only in traffic (slope $-0.032$ [$-0.051$, $-0.014$]), where $\beta$ also rises with $C$ for Det and JEPA.

\emph{Inverse dynamics and family differences.} At equal
factual error, JEPA+IDM and JEPA have similar reaction capture (pooled difference in $\beta$ $+0.001$ [$-0.003$,
0.005]). Two-sided comparisons with Det show lower $\beta$ for every generative family: AR by 0.10, diffusion by 0.09
and EBM by 0.22, with all CIs excluding 0.

\emph{Action strength.} Only in the market does $\beta$ reach half its maximum within the grid, at 0.4--0.6$\times$
the base strength. In arena, and in traffic for all families except the two inert ones, $\beta$ is already above half
its maximum at 0.1$\times$. In these settings, reaction capture depends more on the model family than on the size of
the action.

\paragraph{Compute.} The \nRuns{} runs on seeds 0--2 used \nDevices{} H100 GPUs for \wallHoursGrid{} hours, about
\gpuHours{} GPU-hours, plus \gpuHoursPrep{} GPU-hours of tuning and pilots. Two to five runs shared each GPU, so the
sum of per-run wall-clock times is larger (\runHours{} hours). A single run took between 10 minutes (AR) and 33 minutes
(EBM) while sharing a GPU. The three extra seeds (\nExtraRuns{} runs) took a further \gpuHoursSeeds{} GPU-hours on up
to \nDevicesSeeds{} GPUs over \wallHoursSeeds{} hours.

\end{document}